\documentclass[journal]{IEEEtran}

\usepackage{amsmath,amssymb,amsfonts}
\usepackage{algorithm}
\usepackage{algorithmic}
\usepackage{array}
\usepackage{booktabs}
\usepackage{multirow}
\usepackage[caption=false,font=footnotesize,labelfont=sf,textfont=sf]{subfig}
\usepackage{textcomp}
\usepackage{stfloats}
\usepackage{url}
\usepackage{graphicx}
\usepackage{xcolor}
\usepackage{cite}
\usepackage{cleveref}
\usepackage{rigidnotation}
\usepackage{tikz}
\usetikzlibrary{arrows.meta,positioning}
\usepackage{overpic}
\usepackage{listings}

\lstdefinestyle{shell}{
  language=bash,
  basicstyle=\scriptsize\ttfamily,
  keywordstyle={},
  commentstyle=\color[gray]{0.4},
  columns=fullflexible,
  keepspaces=true,
  upquote=true,
  breaklines=true,
  frame=none,
  aboveskip=3pt,
  belowskip=0pt,
}

\newcommand{\eventlabel}[1]{\rotatebox{90}{\setlength{\fboxsep}{0.6pt}%
  \colorbox{white}{\scriptsize\color[gray]{0.35}#1}}}
\definecolor{axiacolor}{HTML}{0072B2}
\definecolor{ft300color}{HTML}{D55E00}
\newcommand{\legendline}[1]{\tikz[baseline=-0.5ex]\draw[line width=0.8pt,#1] (0,0) -- (0.6,0);}

\graphicspath{{figures/}}
\newcommand{\bbm}{\begin{bmatrix}}
\newcommand{\ebm}{\end{bmatrix}}
\newcommand{\Vector}[1]{\boldsymbol{\mathbf{#1}}}
\newcommand{\Matrix}[1]{\boldsymbol{\mathbf{#1}}}

\newcommand{\Transpose}{^\mathsf{T}}
\newcommand{\Real}{\mathbb{R}}

\newcommand{\IdentityMatrix}[1]{\Matrix{1}_{#1}}
\newcommand{\Skew}[1]{\left[#1\right]_\times}

\newcommand{\CrossP}{\times}

\newcommand{\NormalDistribution}[2]{\mathcal{N}\left(#1,#2\right)}
\newcommand{\InertiaMatrix}{\Matrix{I}}

\crefformat{equation}{(#2#1#3)}
\crefname{figure}{Fig.}{Figs.}
\Crefname{figure}{Fig.}{Figs.}
\crefname{table}{Table}{Tables}
\Crefname{table}{Table}{Tables}
\crefname{section}{Section}{Sections}
\Crefname{section}{Section}{Sections}
\crefname{subsection}{Section}{Sections}
\Crefname{subsection}{Section}{Sections}
\crefname{subsubsection}{Section}{Sections}
\Crefname{subsubsection}{Section}{Sections}
\crefname{algocf}{Algorithm}{Algorithms}
\Crefname{algocf}{Algorithm}{Algorithms}
\crefname{assertion}{Assertion}{Assertions}
\Crefname{assertion}{Assertion}{Assertions}

\definecolor{TODORED}{rgb}{0.85,0,0}
\definecolor{darkgreen}{rgb}{0.0, 0.5, 0.0}
\newif\ifdraft
\drafttrue
\ifdraft
  \newcommand{\todo}[1]{{\color{TODORED}[TODO: #1]}}
\else
  \newcommand{\todo}[1]{}
\fi

\SetConciseNotation
\NewRigidNotation{Twist}{\Vector{\xi}}
\NewRigidNotation{SensorWrench}{w}
\NewRigidNotation{SensorLinearVelocity}{v}
\NewRigidNotation{SensorAngularVelocity}{\Vector{\omega}}
\NewRigidNotation{SensorLinearAcceleration}{a}
\NewRigidNotation{SensorAngularAcceleration}{\Vector{\alpha}}
\NewRigidNotation{SensorGravity}{g}

\NewDocumentCommand\Bias{}{\Vector{b}}
\NewDocumentCommand\BiasDot{}{\dot{\Vector{b}}}
\NewDocumentCommand\GripCorr{}{\Vector{\delta}}
\NewDocumentCommand\ObjParams{}{\Vector{\varphi}}

\NewDocumentCommand\PayloadParams{}{\Vector{\theta}}
\NewDocumentCommand\Grasp{}{\gamma}

\begin{document}

\title{Continuous Force-Torque Sensor Bias Estimation\\ Integrated With Payload Identification}

\author{Philippe~Nadeau, Miguel~Angel~Rogel~Garcia, and~Jonathan~Kelly}

\maketitle

\begin{abstract}
Force-torque (FT) sensing is critical for precise, contact-rich robotic applications.
Six-axis FT sensors are commonly attached to the wrist of robot manipulators to measure the external wrenches acting on the robot end-effector.
However, FT sensors exhibit a bias that drifts over time due to thermal and mechanical stresses, among other factors. 
The bias is commonly modelled as a constant offset, although this assumption does not hold for long-duration tasks.
We propose a framework that continuously estimates the FT sensor bias, its drift, and the payload inertial parameters from estimated sensor motion.
We validate our framework in simulation and on real hardware, including two real robots and three FT data sources. 
Our experimental results demonstrate that the gripper and object inertial parameters can be identified simultaneously, with both the sensor kinematics estimator and the bias-payload estimator being essential for accurate identification. 
We provide open-source ROS 2 packages of our framework's implementation at \url{http://tiny.cc/ft_unbias_ros}.
\end{abstract}

\section{Introduction}
\label{sec:intro}

Sensing the forces and torques (i.e., the \textit{wrench}) applied at the end-effector of a robot manipulator is crucial for many applications.
Wrench sensing enables force-guided operations, such as insertion \cite{qiao1993robotic} or sanding \cite{maric2020collaborative}, allowing the robot to detect contacts on its end-of-arm tooling \cite{bicchi1993contact}, and enabling identification of the inertial parameters (i.e., mass, centre of mass (CoM), and moments of inertia) of a grasped object \cite{nadeau2023sum}.
For serial manipulators, the wrench can be computed from joint torque sensors or measured using a six-axis force-torque (FT) sensor mounted at the wrist.
Many robots lack joint torque sensors, and for robots that include them, inaccurate dynamic models may still introduce errors in wrench computation.
Thus, dedicated wrist FT sensors are often preferred, and some robot manufacturers (e.g., Universal Robots) integrate FT sensors into their manipulators.

Despite their advantages, FT sensor measurements are affected by a bias that drifts over time, caused by the compounding effects of temperature changes, mechanical stresses, and other factors~\cite{kroger200812d}.
The common practice is to \textit{zero} the sensor before a task, which suffices when the task is short.
While seemingly simple, zeroing the sensor requires the pose and inertial parameters of the payload (e.g., a gripper holding an object) to be known precisely.
In practice, long-running tasks and unknown payloads make zeroing the sensor an ineffective solution.

Knowledge of the gripper's inertial parameters is important to distinguish between the wrench due to gravity from the wrench due to external contacts \cite{kubus2008improving}.
Many applications, including dynamic manipulation~\cite{mason1993dynamic} and stable object placement~\cite{nadeau2025stable}, also require estimates of the grasped object's inertial parameters.
Inertial parameters can also be used as a signature to identify the grasped object without relying on vision \cite{kubus2007online}.

\begin{figure}[t]
\centering
\setlength{\tabcolsep}{0.6pt}
\newcommand{\snap}[1]{\includegraphics[width=0.245\columnwidth]{figures/trajectory/#1}}
\newcommand{\stage}[1]{\footnotesize\strut#1}
\begin{tabular}{cccc}
\snap{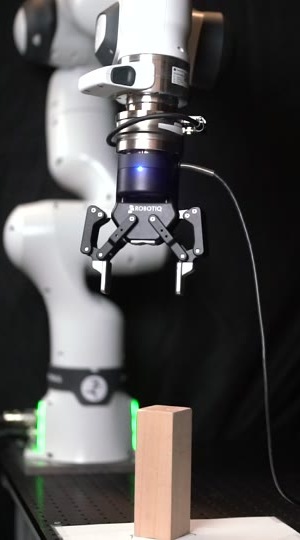} & \snap{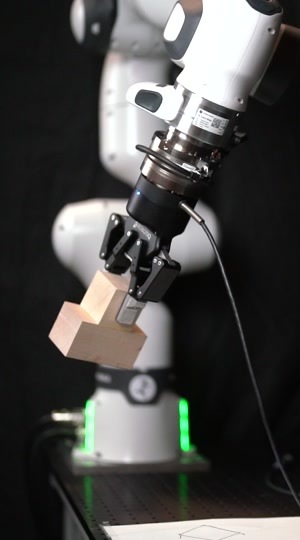} & \snap{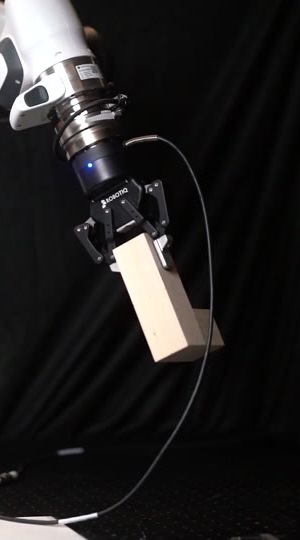} & \snap{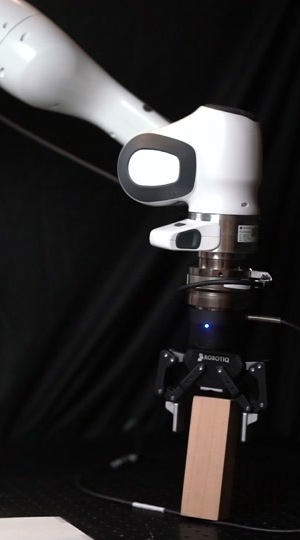} \\
\stage{Gripper rocking} & \stage{Object rocking} & \stage{Transport} & \stage{Place} \\
\end{tabular}
\\[20pt]
\begin{overpic}[width=\columnwidth]{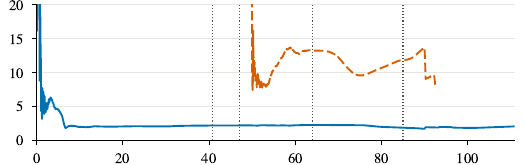}
  \put(0,0){\tikz[overlay,x=\unitlength,y=\unitlength]\draw[-{Stealth[length=6pt,width=4.5pt]},line width=0.8pt,black] (12.50,39.43) -- (14.39,30.89);}
  \put(0,0){\tikz[overlay,x=\unitlength,y=\unitlength]\draw[-{Stealth[length=6pt,width=4.5pt]},line width=0.8pt,black] (37.50,39.43) -- (52.53,30.89);}
  \put(0,0){\tikz[overlay,x=\unitlength,y=\unitlength]\draw[-{Stealth[length=6pt,width=4.5pt]},line width=0.8pt,black] (62.50,39.43) -- (68.14,30.89);}
  \put(0,0){\tikz[overlay,x=\unitlength,y=\unitlength]\draw[-{Stealth[length=6pt,width=4.5pt]},line width=0.8pt,black] (87.50,39.43) -- (80.09,30.89);}
\end{overpic}
\caption{Our pipeline in action. Top: successive stages of the trajectory, each shown with a different test object. Bottom: average centre of mass estimation error (\%) for the gripper (solid) and the object (dashed) along time (s).}
\label{fig:trajectory}
\end{figure}

In this paper, we propose a framework that continuously estimates the FT sensor bias, its drift, and the payload inertial parameters from the estimated motion of the FT sensor, which we refer to as sensor kinematics.
Estimating the FT sensor kinematics by filtering the joint positions, velocities, and accelerations, yields better results than observing the sensor's motion with an inertial measurement unit~\cite{kroger200812d}.
Closest to our work, \cite{kubus2008improving} estimates the payload inertial parameters jointly with constant sensor offsets.
However, their approach does not track bias drift and requires a bias reset every time an object is picked up.
More recently, \cite{shaker2026realtime} proposed a recursive least-squares estimation of the sensor bias jointly with the payload mass and CoM.
However, their method neglects the end-effector velocity and acceleration, does not identify the inertia tensor, models the bias as a constant, and does not address changing payloads.
Instead, we separate the effect of the payload on the FT sensor into gripper and object contributions.
We can then retain the gripper's inertial parameters across tasks while re-estimating the object's after each grasp.
Specifically, our contributions are:
\begin{itemize}
  \item a pipeline comprising two Kalman filters estimating sensor kinematics, drifting FT sensor bias, and inertial parameters of the gripper and grasped object;
  \item experiments in simulation and on real hardware, including two real robots (Franka Research 3 and UR5) and two FT sensors (FT300-S and Axia80); and
  \item an open-source ROS~2 package implementation.
\end{itemize}

Our framework runs transparently alongside any application and continuously provides an unbiased wrench, an estimate of the external wrench, and the payload inertial parameters.

\section{System Overview}
\label{sec:overview}
\begin{figure}[b]
  \centering
  \colorlet{stepone}{orange!90!black}
  \colorlet{steptwo}{green!60!black}
  \colorlet{stepthree}{blue!70!cyan}
  \begin{tikzpicture}[
      node distance=3mm and 5mm,
      blk/.style={draw, line width=1pt, rounded corners=2pt, align=center, font=\footnotesize,
                  minimum height=8mm, text width=17mm},
      num/.style={draw, line width=0.8pt, circle, inner sep=0.6pt, font=\scriptsize},
      arr/.style={-{Stealth[length=2mm]}, thick},
      still/.style={inner sep=0pt, anchor=north}]
    \node[blk, draw=stepone] (joint) {Joint KF};
    \node[blk, draw=steptwo, right=of joint] (fk) {FT sensor kinematics};
    \node[blk, draw=stepthree, right=of fk] (bias) {Bias, drift \&\\ payload KF};
    \node[font=\footnotesize, above=of joint] (q) {Robot state};
    \node[font=\footnotesize, above=of bias] (w) {FT measurements};
    \node[num, draw=stepone] at ([shift={(-1.3mm,1.3mm)}]joint.north west) {1};
    \node[num, draw=steptwo] at ([shift={(-1.3mm,1.3mm)}]fk.north west) {2};
    \node[num, draw=stepthree] at ([shift={(-1.3mm,1.3mm)}]bias.north west) {3};
    \coordinate (c1) at ([yshift=-10.5mm]joint.south);
    \node[inner sep=0pt] (s1) at ([shift={(0.33mm,-0.39mm)}]c1)
      {\includegraphics[height=15.7mm]{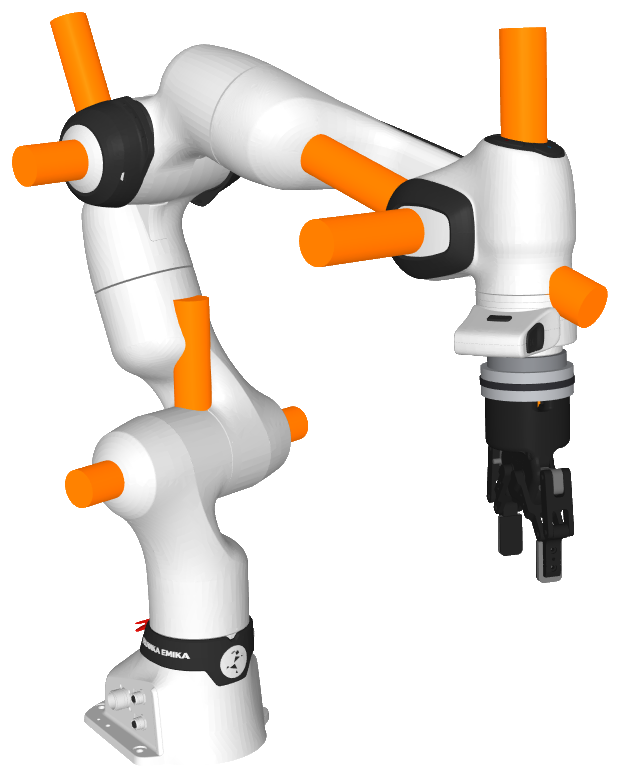}};
    \node[still] (s2) at ([yshift=-1.5mm]fk.south)
      {\includegraphics[height=18mm]{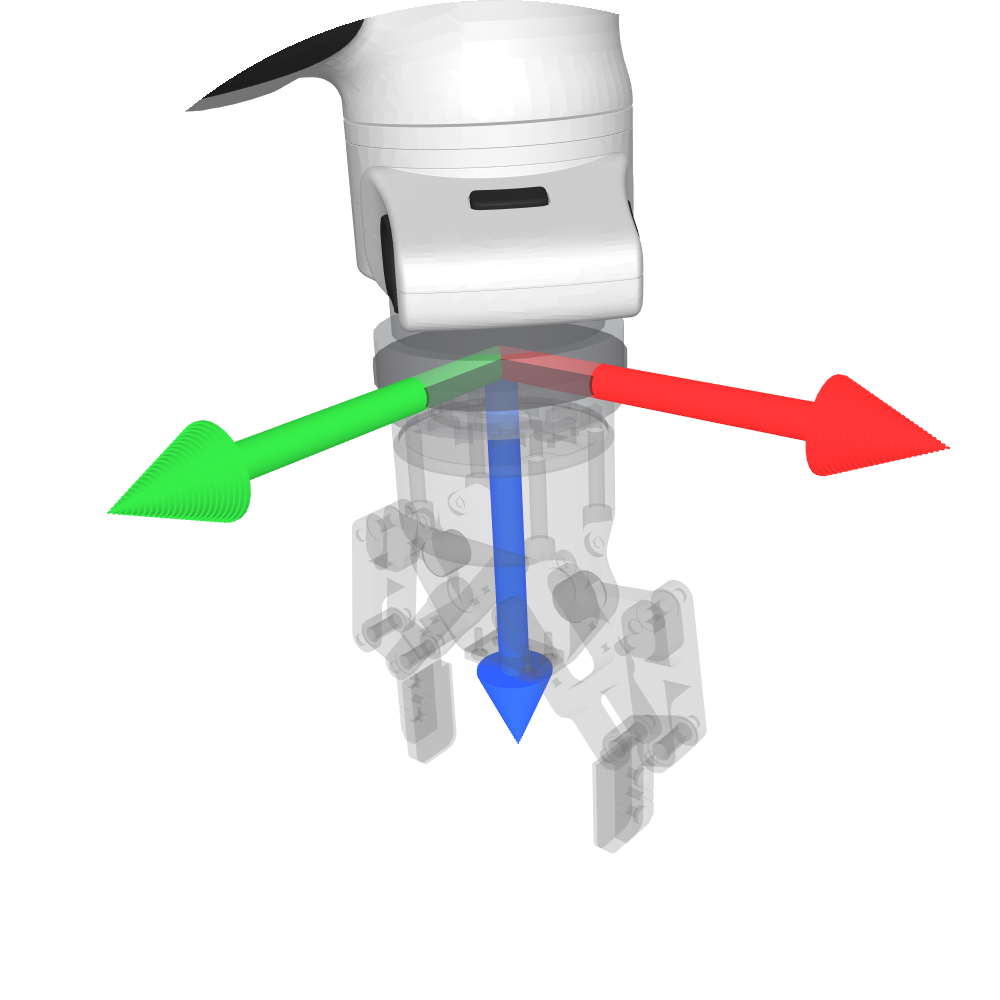}};
    \node[still] (s3) at ([yshift=-1.5mm, xshift=-2mm]bias.south)
      {\includegraphics[height=18mm]{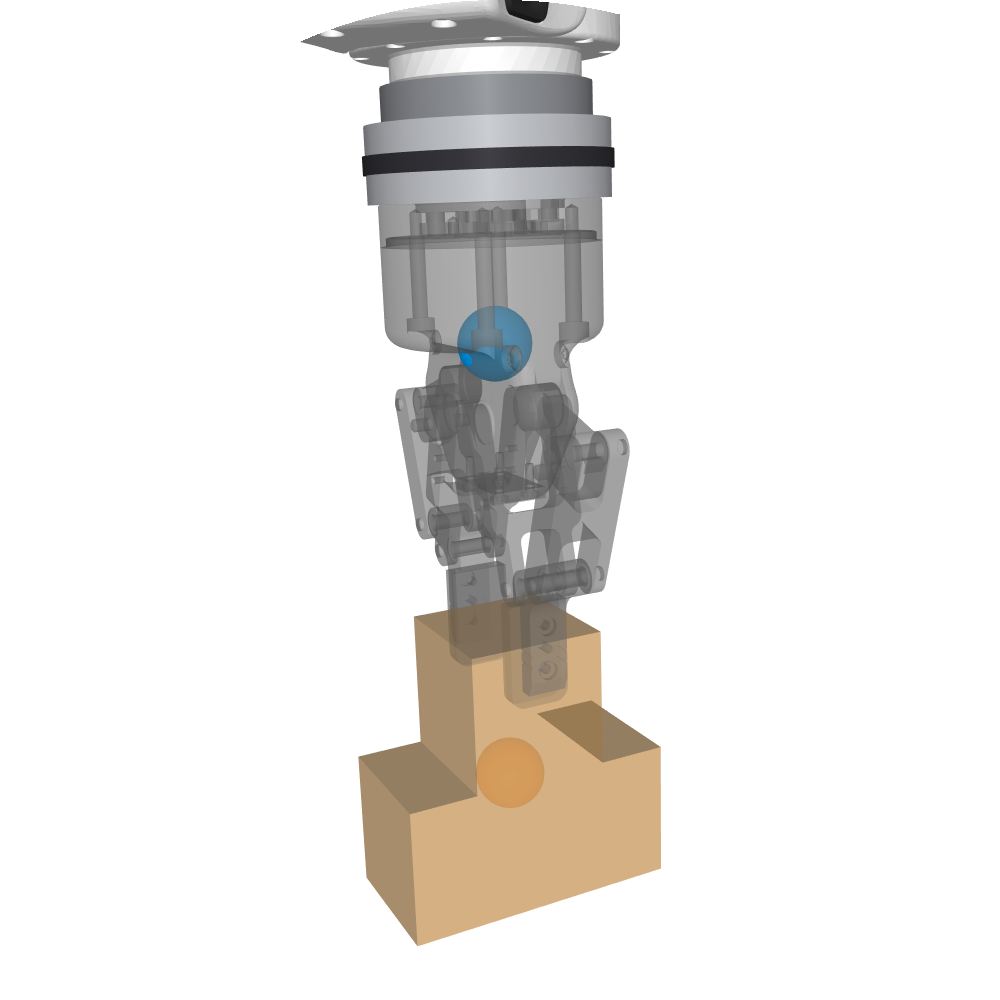}};
    \draw[stepone, line width=0.8pt] (c1) circle (9mm);
    \draw[steptwo, line width=0.8pt] (s2.center) circle (9mm);
    \draw[stepthree, line width=0.8pt] (s3.center) circle (9mm);
    \node[font=\footnotesize, anchor=north, align=center, inner sep=1pt] (out)
      at ([yshift=-21.5mm]bias.south) {compensated wrench,\\inertial parameters};
    \draw[arr] (q) -- (joint);
    \draw[arr] (joint) -- (fk);
    \draw[arr] (fk) -- (bias);
    \draw[arr] (w) -- (bias);
    \draw[arr] ([xshift=7.5mm]bias.south) -- ([xshift=7.5mm]bias.south |- out.north);
  \end{tikzpicture}
  \caption{Overview of the estimation pipeline. (i) A Kalman filter (KF) estimates joint kinematics from joint encoder measurements. (ii) The estimated joint states are used to compute the force-torque sensor (FT) kinematics. (iii) A second KF jointly estimates the FT sensor bias and its drift, yielding unbiased FT readings alongside gripper and object inertial parameter estimates. Simulated stills show the joint axes (i), the sensor frame (ii), and the centres of mass of the gripper (blue) and object (orange) (iii).
}
  \label{fig:pipeline}
\end{figure}

As illustrated in \Cref{fig:pipeline}, the proposed system consists of three stages.
First, a Kalman filter estimates the joint positions, velocities, and accelerations from the joint encoder measurements, as described in \Cref{sec:joint_kf}.
Second, the estimated joint states are used to compute the kinematics of the FT sensor, as described in \Cref{sec:kinematics}.
Third, a second Kalman filter jointly estimates the FT sensor bias, its drift, and the payload inertial parameters, as described in \Cref{sec:bias_kf}.
The full pipeline is implemented in a ROS~2 package that can be easily integrated into a wide variety of robot setups.

\section{Method}
\label{sec:method}

\subsection{Kalman Filter Preliminaries}
Both estimators in this work are linear Kalman filters~\cite{barfoot2024state} with motion and observation models
\begin{align}
  \label{eq:kf_motion}
  \Vector{x}_k &= \Matrix{A}_{k-1}\Vector{x}_{k-1} + \Vector{m}_k, \hspace{10mm} \Vector{m}_k \sim\NormalDistribution{\Vector{0}}{\Matrix{Q}_k},\\
  \label{eq:kf_obs}
  \Vector{y}_k &= \Matrix{C}_k\Vector{x}_k + \Vector{\nu}_k,  \hspace{18.5mm}\operatorname{cov}(\Vector{\nu}_k) = \Matrix{R}_k,
\end{align}
where $k$ is the time step.
At each step, the previous estimate $\hat{\Vector{x}}_{k-1}$ with covariance $\hat{\Matrix{P}}_{k-1}$ is propagated with the predictor
\begin{align}
  \check{\Matrix{P}}_k &= \Matrix{A}_{k-1}\hat{\Matrix{P}}_{k-1}\Matrix{A}_{k-1}\Transpose + \Matrix{Q}_k, &
  \check{\Vector{x}}_k &= \Matrix{A}_{k-1}\hat{\Vector{x}}_{k-1},
\end{align}
and corrected with the measurement $\Vector{y}_k$:
\begin{align}
  \Matrix{K}_k &= \check{\Matrix{P}}_k\Matrix{C}_k\Transpose\big(\Matrix{C}_k\check{\Matrix{P}}_k\Matrix{C}_k\Transpose + \Matrix{R}_k\big)^{-1},\\
  \hat{\Matrix{P}}_k &= (\IdentityMatrix{} - \Matrix{K}_k\Matrix{C}_k)\check{\Matrix{P}}_k,\\
  \hat{\Vector{x}}_k &= \check{\Vector{x}}_k + \Matrix{K}_k(\Vector{y}_k - \Matrix{C}_k\check{\Vector{x}}_k).
\end{align}
Therefore, each filter is defined by its state $\Vector{x}$, transition matrix $\Matrix{A}$, process noise covariance matrix $\Matrix{Q}$, measurement $\Vector{y}$, observation matrix $\Matrix{C}$, and measurement noise covariance matrix $\Matrix{R}$.
These symbols are reused for both filters, defined in \cref{sec:joint_kf,sec:bias_kf}, where the time index is omitted for brevity.

\subsection{Joint State Estimation}
\label{sec:joint_kf}

The positions, velocities, and accelerations of the $n$ joints are estimated with the state $\Vector{x} = [\Vector{q}\Transpose,\ \dot{\Vector{q}}\Transpose,\ \ddot{\Vector{q}}\Transpose]\Transpose\in\Real^{3n}$.
Assuming the joint jerk is zero-mean white Gaussian noise, according to \cite{nadeau2024automated}, the discrete-time process is
\begin{align}
  \label{eq:joint_A}
  \Matrix{A} &= \bbm \IdentityMatrix{n} & \Delta t\,\IdentityMatrix{n} & \tfrac12\Delta t^2\IdentityMatrix{n} \\ \Matrix{0} & \IdentityMatrix{n} & \Delta t\,\IdentityMatrix{n} \\ \Matrix{0} & \Matrix{0} & \IdentityMatrix{n} \ebm, \\
  \label{eq:joint_Q}
  \Matrix{Q} &= \bbm
    \tfrac{1}{20}\Delta t^5\Matrix{Q}_j & \tfrac18\Delta t^4\Matrix{Q}_j & \tfrac16\Delta t^3\Matrix{Q}_j \\
    \tfrac18\Delta t^4\Matrix{Q}_j & \tfrac13\Delta t^3\Matrix{Q}_j & \tfrac12\Delta t^2\Matrix{Q}_j \\
    \tfrac16\Delta t^3\Matrix{Q}_j & \tfrac12\Delta t^2\Matrix{Q}_j & \Delta t\,\Matrix{Q}_j \ebm,
\end{align}
where $\Delta t$ is the joint sampling period, and the diagonal matrix $\Matrix{Q}_j$ sets how quickly each joint's acceleration is expected to change.
In this work, we used $2.5\times10^{-5}$~rad$^2$/s$^5$ for all joints.
The encoders measure the joint positions and velocities, such that
\begin{equation}
  \label{eq:joint_meas}
  \Vector{y} = \bbm \Vector{q} \\ \dot{\Vector{q}}\ebm,\quad\text{and}\quad
  \Matrix{C} = \bbm \IdentityMatrix{n} & \Matrix{0} & \Matrix{0} \\ \Matrix{0} & \IdentityMatrix{n} & \Matrix{0} \ebm.
\end{equation}

For this filter, the measurement noise covariance matrix $\Matrix{R}$ can be set to a diagonal matrix with the entries experimentally determined by measuring the variance of the encoder readings when the robot is stationary.

\subsection{Sensor-Frame Kinematics}
\label{sec:kinematics}

Product-of-exponentials forward kinematics \cite{lynch2017modern} gives the end-effector pose, where the sensor is assumed to be located, along with the Jacobian $\Matrix{J}$ relating joint velocities to sensor velocity via $[\SensorLinearVelocity\Transpose\ \SensorAngularVelocity\Transpose]\Transpose = \Matrix{J}\dot{\Vector{q}}$.
The sensor acceleration is
\begin{equation}
  \label{eq:sensor_kinematics}
  \bbm \SensorLinearAcceleration \\ \SensorAngularAcceleration \ebm
  = \Matrix{J}\ddot{\Vector{q}} + (\Matrix{H}\dot{\Vector{q}})\dot{\Vector{q}} - \bbm \SensorGravity \\ \Vector{0} \ebm~,
\end{equation}
where $\SensorGravity$ is the gravitational acceleration.
The Hessian $\Matrix{H}$ is assembled from the columns of $\Matrix{J}$ following \cite{haviland2023manipulator}.
The velocities and accelerations are expressed in the sensor frame from the orientation given by forward kinematics.

\subsection{Payload Wrench Model}
\label{sec:wrench}
We assume that the measured wrench $\SensorWrench$ is due to the payload's inertia and a slowly drifting bias $\Bias$:
\begin{equation}
  \label{eq:wrench}
  \SensorWrench = \Matrix{D}\PayloadParams + \Bias.
\end{equation}
The payload's inertial parameters are grouped into
\begin{equation}
  \label{eq:inertial_params}
  \PayloadParams = \bbm m \\ m\Vector{c} \\ \Vector{h} \ebm \text{with }
  \Vector{h} = [I_{xx}\ I_{xy}\ I_{xz}\ I_{yy}\ I_{yz}\ I_{zz}]\Transpose,
\end{equation}
and with mass $m$, centre of mass $\Vector{c}$, and the entries $\Vector{h}$ of the inertia matrix $\InertiaMatrix$ defined relative to the sensor frame.
The data matrix $\Matrix{D}\in\Real^{6\times10}$ depends on the sensor's linear acceleration, angular velocity and angular acceleration, all expressed in the sensor frame:
\begin{equation}
  \label{eq:data_matrix}
  \Matrix{D} = \bbm
    \SensorLinearAcceleration & \Skew{\SensorAngularVelocity}^2 + \Skew{\SensorAngularAcceleration} & \Matrix{0}_{3\times6} \\
    \Vector{0} & -\Skew{\SensorLinearAcceleration} & \Matrix{L}(\SensorAngularVelocity,\SensorAngularAcceleration)
  \ebm,
\end{equation}
where $\Matrix{L}(\SensorAngularVelocity,\SensorAngularAcceleration)\in\Real^{3\times6}$ is such that $\Matrix{L}\Vector{h} = \InertiaMatrix\SensorAngularAcceleration + \SensorAngularVelocity\CrossP(\InertiaMatrix\SensorAngularVelocity)$, and $\Skew{\cdot}$ is the skew-symmetric matrix operator.

We exploit the fact that inertial parameters are additive to split the payload into gripper and object contributions.
While we can assume that the gripper will stay fixed during operations, the grasped object is likely to change.
The separation of the payload into gripper and object contributions also enables specifying a low-uncertainty prior for the gripper inertial parameters (e.g., based on manufacturer specifications) to which a small additive correction can be estimated.
Hence, we formulate the total payload inertial parameters as the sum of the configured gripper $\PayloadParams_0\in\Real^{10}$, a correction $\GripCorr\in\Real^{10}$ to the gripper inertial parameters, and the inertial parameters of the object $\ObjParams\in\Real^{10}$: 
\begin{equation}
  \label{eq:split}
  \PayloadParams = \PayloadParams_0 + \GripCorr + \Grasp\ObjParams,
\end{equation}
with $\Grasp\in\{0,1\}$ indicating whether an object is currently grasped. 

\subsection{Bias and Payload Estimation}
\label{sec:bias_kf}
Our framework is based on the assumption that force-torque sensor measurements are affected by a bias that drifts over time \cite{kroger200812d}.
Cancelling the drifting bias is crucial for accurate payload identification, but the bias and payload are coupled: in any given pose, the effect of gravity on the payload is indistinguishable from a bias in the sensor.
Hence, our framework estimates the bias $\Bias$, its drift $\BiasDot$, and the payload inertial parameters $\PayloadParams$ simultaneously, using the robot's motion to separate them.

As explained in \cref{sec:wrench}, we estimate a correction $\GripCorr$ to the configured gripper inertial parameters $\PayloadParams_0$ (or a zero vector if unknown) while also estimating the object inertial parameters $\ObjParams$.
The state vector to be estimated is therefore $\Vector{x} = [\GripCorr\Transpose,\ \ObjParams\Transpose,\ \Bias\Transpose,\ \BiasDot\Transpose]\Transpose\in\Real^{32}$.

Following \cite{nadeau2024automated}, we assume that the bias drift follows a random walk, and that $\GripCorr$ and $\ObjParams$ are constant between grasp events, which gives 
\begin{align}
  \label{eq:bias_A}
  \Matrix{A} &= \operatorname{diag}\!\left(\IdentityMatrix{20},\ \bbm \IdentityMatrix{6} & \Delta t\,\IdentityMatrix{6} \\ \Matrix{0} & \IdentityMatrix{6} \ebm\right), \\
  \label{eq:bias_Q}
  \Matrix{Q} &= \operatorname{diag}\!\left(\Matrix{0}_{20},\ \bbm \tfrac13\Delta t^3\Matrix{Q}_b & \tfrac12\Delta t^2\Matrix{Q}_b \\ \tfrac12\Delta t^2\Matrix{Q}_b & \Delta t\,\Matrix{Q}_b \ebm\right),
\end{align}
where $\Delta t$ is the force-torque sampling period, and the diagonal matrix $\Matrix{Q}_b = \operatorname{diag}(q_{fx},q_{fy},q_{fz},q_{\tau x},q_{\tau y},q_{\tau z})$ determines how quickly the drift may change along the corresponding force or torque axis.
We set $\Matrix{Q}_b = r^2/\tau$, where $r$ is the largest expected drift rate over an interval $\tau$. 
From still sensor measurements, we use $r = 0.15$~N/min ($0.006$~N$\cdot$m/min for torques) and $\tau = 10$~min.

Substituting \cref{eq:split} into \cref{eq:wrench} and solving for the measured wrench gives
\begin{align}
  \label{eq:split_wrench}
  \SensorWrench &= \Matrix{D}\PayloadParams_0 + \Matrix{D}\GripCorr + \Grasp\Matrix{D}\ObjParams + \Bias\\
  &= \Matrix{D}\PayloadParams_0 + \underbrace{\bbm \Matrix{D} & \Grasp\Matrix{D} & \IdentityMatrix{6} & \Matrix{0}_6 \ebm}_{\Matrix{C}\in\Real^{6\times32}}\Vector{x}.
\end{align}
The measurement model can therefore be stated as
\begin{equation}
  \label{eq:split_meas}
  \Vector{y} = \SensorWrench - \Matrix{D}\PayloadParams_0 = \Matrix{C}\Vector{x} + \Vector{\nu},
\end{equation}
where $\Vector{\nu} = \tilde{\Matrix{D}}\PayloadParams + \Vector{n}$ combines the sensor noise $\Vector{n}$ and the error $\tilde{\Matrix{D}}$ in the data matrix due to the estimated kinematics.

Treating the entries of $\tilde{\Matrix{D}}$ as independent and zero-mean with variances $v_{ij}$, and the entries of $\Vector{n}$ as independent with variances $s_i$, according to \cite{dekoning1984optimal}, the measurement covariance $\Matrix{R}$ is diagonal with entries
\begin{equation}
  \label{eq:R}
  R_i = s_i + \sum_{j=1}^{10} v_{ij}\left(\bar{\theta}_j^2 + P_{\theta,j}\right), \quad i = 1,\dots,6,
\end{equation}
where $\bar{\theta}_j$ and $P_{\theta,j}$ are the estimate and variance of the $j$-th entry of $\PayloadParams$, obtained from the state estimate and covariance through \cref{eq:split}.
Thus, each entry of $\Matrix{D}$ contributes its variance times the expected square of the parameter it multiplies: a heavier payload, or one with uncertain parameters, amplifies kinematic errors, so the filter downweights the measurements.

At each time step, the filter provides the bias estimate $\hat{\Bias}$ and the payload estimate $\hat{\PayloadParams} = \PayloadParams_0 + \hat{\GripCorr} + \Grasp\hat{\ObjParams}$, from which two compensated wrenches are computed:
\begin{align}
  \label{eq:unbiased}
  \Vector{w}_u &= \SensorWrench - \hat{\Bias}, \\
  \label{eq:external}
  \Vector{w}_e &= \SensorWrench - \hat{\Bias} - \Matrix{D}\hat{\PayloadParams} = \Vector{y} - \Matrix{C}\hat{\Vector{x}}.
\end{align}
While $\Vector{w}_u$ is the unbiased wrench, $\Vector{w}_e$ is the wrench that is due to external contacts when they occur.

\section{Experiments and Results}
\label{sec:experiments}
We perform experiments with a Franka FR3 manipulator equipped with a Robotiq 2F-85 gripper and a FT sensor mounted between the robot flange and gripper.
Every experiment is carried out with three wooden objects with different inertial parameters (shown in \Cref{fig:trajectory}).
We consider two different FT sensors: an ATI Axia80-M8 (\textit{Axia}) and a Robotiq FT300-S (\textit{FT300}).
The Axia is sampled at 1 kHz, has a force resolution of 0.04~N and a torque resolution of 0.002~N$\cdot$m.
In contrast, the FT300 is sampled at 100 Hz, has a much coarser resolution, but includes a built-in temperature compensation algorithm to reduce bias drift.
We also report results obtained from the FR3's torque sensors and dynamic model, which we refer to as \textit{FR3 Estimate}, and from a simulated FR3.
The trajectory used in the experiments, shown in \Cref{fig:trajectory}, is designed to represent a typical pick-and-place operation.
Although the trajectory is not optimized for payload identification, the identifiability of the inertial parameters has been verified.

We also evaluate the capability of the proposed method to estimate biases under constant and exponentially decaying drifts.
For these experiments, wrench measurements are injected with known drifting biases: $0.6$~N/min and $0.024$~N$\cdot$m/min (four times the drift we measured on the Axia) for the constant drift, and an exponentially decaying drift $\BiasDot(t) = \BiasDot_0\, e^{-t/\tau}$ with the same initial rate $\BiasDot_0$ and with $\tau = 10$~min.

All experiments are performed from a zero state vector, except for the \textit{Known $\Vector{\theta}_0$} experiment, where the gripper inertial parameters are initially set to their known values.
The \textit{No $\hat{\Matrix{D}}$} experiment directly uses the joint positions and velocities to compute the sensor kinematics, and the joint accelerations are obtained through backward finite differences of the measured velocities.
Mean percentage errors in the estimated mass ($e_m$) and centre of mass ($e_{\Vector{c}}$) of the gripper and of the three objects tested, as computed with the error metrics of \cite{nadeau2022fast}, are reported in \Cref{tab:results} with their standard deviations.
The relative errors in the bias estimate ($e_{\Bias}$) for the constant and exponential drifts are also reported.
Each estimate is taken at the very end of the trajectory.

\begin{figure}[t]
\centering
{\footnotesize\legendline{axiacolor} Axia80-M8\qquad\legendline{ft300color,dash pattern=on 3pt off 1.2pt} FT 300-S}\\[2pt]
\subfloat[Gripper mass identification]{%
  \begin{overpic}[width=\columnwidth]{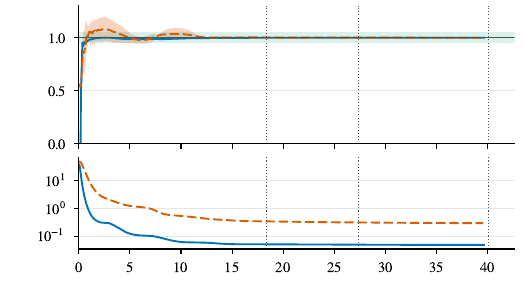}
  \put(3.50,42.90){\makebox(0,0)[b]{\rotatebox{90}{\makebox(0,0){\footnotesize $\hat{m}/\hat{m}_{\mathrm{f}}$}}}}
  \put(3.50,18.45){\makebox(0,0)[b]{\rotatebox{90}{\makebox(0,0){\footnotesize $\sigma_m/\hat{m}_{\mathrm{f}}$ (\%)}}}}
  \put(56.50,3.38){\makebox(0,0)[t]{\footnotesize Time from the first motion (s)}}
  \put(15.60,30.60){\eventlabel{Rock}}
  \put(51.27,30.60){\eventlabel{Approach}}
  \put(68.81,30.60){\eventlabel{Descend}}
  \put(93.73,30.60){\eventlabel{Grasp}}
  \end{overpic}}\\[4pt]
\subfloat[Object mass identification]{%
  \begin{overpic}[width=\columnwidth]{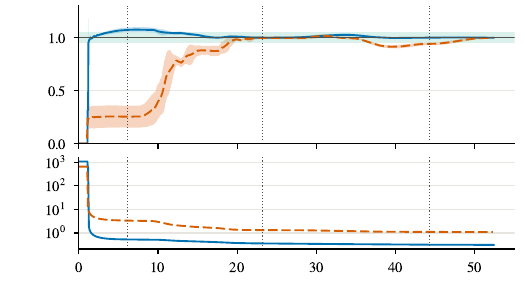}
  \put(3.50,42.90){\makebox(0,0)[b]{\rotatebox{90}{\makebox(0,0){\footnotesize $\hat{m}/\hat{m}_{\mathrm{f}}$}}}}
  \put(3.50,18.45){\makebox(0,0)[b]{\rotatebox{90}{\makebox(0,0){\footnotesize $\sigma_m/\hat{m}_{\mathrm{f}}$ (\%)}}}}
  \put(56.50,3.38){\makebox(0,0)[t]{\footnotesize Time from the lift (s)}}
  \put(24.96,30.60){\eventlabel{Rock}}
  \put(50.69,30.60){\eventlabel{Transport}}
  \put(82.39,30.60){\eventlabel{Place}}
  \end{overpic}}
\caption{Convergence of the mass estimates in the Normal experiment, averaged over the three blocks. Top of each subfigure: the estimate relative to its final value $\hat{m}_{\mathrm{f}}$, with $\pm 1$ standard deviation across blocks shaded and the $\pm 5\%$ band in green. Bottom: the filter's standard deviation of the mass, relative to the same final value.}
\label{fig:convergence}
\end{figure}

Our results clearly indicate that (i) the gripper and object inertial parameters can be identified simultaneously, even with no prior knowledge, (ii) sensor kinematics estimation is critical, and (iii) in the presence of unmodelled dynamics, even a coarse sensor is better than relying on the robot's internal wrench estimate.
Moreover, the bias offset can be estimated accurately even when the drift does not follow the assumed constant drift model.
More generally, our results validate the importance of each component of the proposed framework: the sensor kinematics estimator and the drifting bias payload estimator.
As shown in \Cref{fig:convergence}, the sensor with the highest resolution and sampling rate converges faster to the final estimate; the lack of built-in temperature compensation in the Axia is overcome with our proposed estimator.

To illustrate portability, the ROS package used to perform our experiments was deployed on a Universal Robots UR5e using its built-in wrist force-torque sensor.
Only the robot's model (i.e. via its URDF file), the sensor frame, and the ROS topics were configured, with all other parameters kept unchanged from their default values.
Replaying the same trajectory with an empty 2F-85 gripper, the gripper was identified at the end of the run with $e_m = 4.3\%$ and $e_{\Vector{c}} = 6.6\%$, comparable to the results of \Cref{tab:results}.

\begin{table*}[t]
\centering
\footnotesize
\caption{Mean percentage errors of mass ($e_{m}$) centre of mass ($e_{\Vector{c}}$), and bias ($e_{\Bias}$) identification.}
\label{tab:results}
\setlength{\tabcolsep}{3.5pt}
\begin{tabular}{llcccccc}
\toprule
 & & \multicolumn{2}{c}{Gripper} & \multicolumn{2}{c}{Object} & \multicolumn{2}{c}{Bias} \\
\cmidrule(lr){3-4}\cmidrule(lr){5-6}\cmidrule(lr){7-8}
FT Sensor & Experiment & $e_m$ & $e_{\Vector{c}}$ & $e_m$ & $e_{\Vector{c}}$ & $e_{\Bias}$ (Const.) & $e_{\Bias}$ (Exp.)\\
\midrule
\multirow{3}{*}{ATI Axia80-M8} & Known $\Vector{\theta}_0$ & $2.0 \pm 0.1$ & $2.0 \pm 0.5$ & $5.7 \pm 1.2$ & $8.2 \pm 6.8$ & $0.12 \pm 0.02$ & $0.23 \pm 0.03$ \\
 & Normal & $2.0 \pm 0.1$ & $2.0 \pm 0.5$ & $5.7 \pm 1.2$ & $8.1 \pm 6.8$ & $0.12 \pm 0.02$ & $0.23 \pm 0.03$ \\
 & No $\hat{\Matrix{D}}$ & $17.4 \pm 0.4$ & $5.6 \pm 0.1$ & $32.3 \pm 3.2$ & $29.7 \pm 11.0$ & $0.10 \pm 0.01$ & $0.22 \pm 0.04$ \\
\midrule
Robotiq FT 300-S & Normal & $13.8 \pm 0.3$ & $8.2 \pm 0.2$ & $56.0 \pm 1.8$ & $32.6 \pm 0.7$ & $1.09 \pm 0.10$ & $1.18 \pm 0.07$ \\
\midrule
FR3 Estimate & Normal & $18.6 \pm 1.2$ & $3.5 \pm 0.7$ & $71.9 \pm 25.7$ & $78.7 \pm 24.1$ & $14.03 \pm 1.96$ & $13.10 \pm 2.04$ \\
\midrule
Simulation & Normal & $0.07 \pm 0.03$ & $0.06 \pm 0.01$ & $0.68 \pm 0.22$ & $0.62 \pm 0.16$ & $0.12 \pm 0.02$ & $0.23 \pm 0.03$ \\
\bottomrule
\end{tabular}
\end{table*}

\section{Conclusion}
\label{sec:conclusion}
We have proposed a framework to simultaneously and continuously (i) estimate the kinematics of a manipulator's force-torque sensor, (ii) track the sensor's drifting bias, and (iii) identify the inertial parameters of the robot's payload.
Our solution can be used with any manipulator, without affecting the operation carried out with the robot.
Our approach is implemented as a cascade of two Kalman filters, and our results validate the importance of each component.
While simulation experiments validate our approach in ideal settings, real robot experiments with three measurement sources indicate that our framework can identify the inertial parameters of both the gripper and object accurately.
To make it easy for practitioners to use our pipeline, we provide a turnkey ROS 2 package that can be integrated into a wide variety of robot setups.

\begin{table*}[h]
\centering
\caption{Description of supplementary material.}
\begin{tabular}{lp{0.8\textwidth}}
\toprule
\textbf{URL} & \textbf{Description} \\
\midrule
\url{http://tiny.cc/ft_unbias_ros} & 
\textbf{ROS 2 Package Source Code.}
The source code implementing the proposed framework is freely available in a Git repository at the provided address. 
Instructions for installation and usage are provided in the repository's README file and in the \texttt{docs} folder.
We also provide example of configuration files that can be used to run the framework on any robot. For most users, the vast majority of parameters can be inherited from the default values shipped with the package, with only a few ROS topic names needing to be specified. 
This ease of use is a direct benefit from the integration of our framework in the ROS 2 ecosystem and we verified that any ROS 2 distribution currently supported can be used to run the package.

\hspace{2em} For development purposes, we also provide a Pixi workspace definition file (i.e. a \textit{manifest}) \texttt{pixi.toml} that can be used to automatically install an appropriate ROS environment.
Although most useful for ongoing development, the Pixi manifest can also be used in practice to quickly set up an environment, run our package, and for instance, identify payload inertial parameters on a robot (e.g., as part of a system initialization routine).
\\ 
\url{http://tiny.cc/rosbags} & 
\textbf{Experimental Data.} 
To enable practitioners to reproduce the results included in this paper, we provide a dataset containing the robot states and wrench measurements recorded during our experiments.
The data is provided as \textit{ROS bags} such that it can be very easily replayed in the environment provided by our package. Reproducing our results should be as simple as running the following commands, each in its own terminal:
\begin{lstlisting}[style=shell]
ros2 launch ft_bias_payload_ros_estimator estimator.launch.py \
  config:=$PWD/src/ft_bias_payload_ros_estimator/config/experiments/axia_normal.yaml \
  use_sim_time:=true
ros2 topic echo /ft_bias_payload_estimator/object_inertia --field inertia.m
ros2 bag play data/bags/axia80_{object}--clock
\end{lstlisting}
\\
\bottomrule
\end{tabular}
\label{tab:supplementary}
\end{table*}

\bibliographystyle{IEEEtran}
\bibliography{rap-references}
\end{document}